\documentclass[12pt]{article}

\usepackage[utf8]{inputenc}      
\usepackage[T1]{fontenc}         
\usepackage{lmodern}             
\usepackage{natbib}              
\usepackage{graphicx}            
\usepackage{amsmath,amssymb}     
\usepackage{booktabs}           
\usepackage{hyperref}            
\usepackage{setspace}            
\usepackage{geometry}
\usepackage{float}
\usepackage{listings}
\usepackage{xcolor}
\usepackage{enumitem}   
\usepackage{booktabs}
\usepackage{subcaption}

\lstdefinestyle{promptstyle}{
  basicstyle=\ttfamily\small,
  keywordstyle=\color{blue},
  stringstyle=\color{purple},
  commentstyle=\color{gray},
  numbers=none,
  frame=single,
  breaklines=true,
  postbreak=\mbox{\textcolor{red}{$\hookrightarrow$}\space},
  xleftmargin=1em,
  captionpos=b
}

\title{\textbf{Language Differences in Large Language Model Responses to Personality Assessment using Situational Judgment Tests}\\
       \large Evidence for partial cross-language consistency of ChatGPT using a Situational Judgement Test (SJT) to measure personality}

\author{
  Maximilian Paul \thanks{Email: m.paul@phb.de} \\
  Work unit of Psychological Assessment and Differential Psychology \\
  Berlin Psychological University
  \and 
  Patrick Mussel\thanks{Email: p.mussel@phb.de} \\
  Work unit of Psychological Assessment and Differential Psychology  \\
  Berlin Psychological University
}

\date{\today}

\begin{document}

\maketitle

\begin{abstract}
\noindent
Research on the output of large language models (LLMs) when prompted with personality measures developed for the assessment of human personality has pinpointed the problem of demanding introspection from a model designed to make predictions from context. In order to systematically study typical LLM behavior along a psychologically meaningful concept in a contextualized setting, we assess the output of a legacy model (GPT-3.5 Turbo) when repeatedly prompted over 100 calls with a Situational Judgement Test (SJT) developed for the measurement of Big-Five personality facets in humans in two language conditions (German vs. English). While no uniform mimicry of human derived SJT scores is observed, repeated calls appear temporally reliable. A Bayesian item-level model shows little evidence for a language effect on SJT-responses for three out of the Big-Five personality facets included. Additionally, descriptive facet ordering (O > C > A > E > N) repeats across language condition and posterior contrasts reveal that language gaps across identical facets appear smaller than average within language gaps across all facets. These results point toward some behavioral regularity of GPT-3.5 Turbo responses across language conditions in the context of human personality facets and tackle the methodological challenges of applying human-derived behavioral descriptors to the non-human substrate. 
\end{abstract}

\noindent \textbf{Keywords:} Large Language Models, ChatGPT, Psychometrics, Big-Five-Personality-Traits, Psychology

\section{Introduction}

With the widespread adoption of Large Language Models (LLMs) in the general public \citep{Liang2025}, rigorously understanding their behavior has become a task of great relevance for safe and effective development of such complex systems. While psychological research has developed tools for understanding complex human systems over the course of the last century, their application to complex non-human systems is not trivial. \\

Accordingly, a considerable effort has been devoted to the development of benchmark tests in order to understand the models abilities in solving problems and reasoning \citep{Shao2024}. Given the frequent usage of terms such as "commonsense reasoning" when describing the benchmarking objectives of LLMs (i.e. \citet{Davis2023}), it must be acknowledged that concepts like "commonsense" are deeply rooted in the human experience. \\
As a consequence of this transfer of human-derived concepts onto LLMs, researchers have described the growing tendency of anthropomorphizing LLMs both in development and scientific reception, pointing out the use of "black-box" testing akin to the behaviorist paradigm that has emerged in the psychological sciences \citep{IbrahimCheng2025}. Simultaneously, as LLM adoption increases, it is often argued that in order to have human-value-aligned and therefore safe LLMs, not only the performance, but also the process according to which LLMs arrive at reasoning-like abilities must be investigated \citep{Zhao2024}. From a technical perspective, this question can be investigated through explainability techniques that aim to shed light onto the opaque algorithms driving LLMs by providing mechanistic interpretability that involves the algorithm's structural components such as neurons and attention heads (see \citet{Zhao2024} for an overview). \\

From a behavioral perspective, answering the question of \textbf{how} LLMs arrive at answers involves a systematic description of the behavioral space. Consequently, the task of understanding how LLMs respond when prompted with questionnaires designed for measuring human personality traits has received significant attention \citep{Wen2024}, with i.a. \citet{Romero2024} applying a personality measure to GPT-3.5 Turbo in differing languages. However, unlike the endeavour of explaining the model by its internal mechanisms, applying a psychometric test falls under the umbrella of evaluating an LLM on its input-output behavior, similar to a benchmarking task, but comes with several important distinctions. Firstly, unlike benchmarking tests that are specifically created for the evaluation of LLMs, personality tests were developed to systematically categorize human behavior (e.g. \citet{john1999bigfive}). Accordingly, they apply to the bounds of human behavior and do not trivially extend to the behavior of other intelligent systems. Secondly, as e.g. \citet{kyllonen2018ability} describe, one common conceptualization in psychology refers to behavior measured with personality tests as typical performance while behavior measured using intelligence tests is called maximal performance. Consequently, if one were to ignore the anthropomorphization issue and believed all assumptions of psychometric tests extended to LLMs (which, in practice is not possible), applying a psychometric test on an LLM would render a humanly understandable summary of its typical performance, rather than its maximal performance as a benchmarking test does. Given the fact that in many of the real world use-cases of LLMs typical performance is of high relevancy, one could see the advantages of having a humanly understandable, systematic description of typical behavior of LLMs. At the same time, one has to consider the fact that all existing, well-validated behavior categorization systems stem from and conceptually only apply to human behavior, or more generally, the "human-substrate". \citet{Romero2024} note in their study of the application of a personality questionnaire in different languages to GPT-3.5 that the transfer of instruments developed for the human world to the machine world represents an unprecedented fault line. Consequently, they argue for a substrate-free psychometrics, that is, a psychometrics that applies more generally to intelligent systems. This goal should serve as a common motivation for the study of the application of existing psychometric tests on LLMs.\\

In a comprehensive overview of the literature, \citet{Wen2024} identify that the field of applying psychological tests to LLMs shows a broad range of results, owing to the lack of a unified approach in methodology (i.e. psychological model / test) and research aim. As \citet{Wen2024} point out, one prominent undertaking has been the study of "self-assessment" of LLMs. Whereas earlier research included the use of personality models such as the Myers-Briggs-Type (i.e. \citet{Pan2023}) that have been criticised for lacking scientific merit by psychological researchers \citep{Pittenger1993}, more recent publications utilize the psychologically well-validated Big-Five Personality traits \citep{McCrae1992}, often resorting to measures such as the Big Five Inventory (BFI, \citet{John1991}) or the shorter Ten Item Personality Inventory (TIPI, \citet{Gosling2003}). Using the BFI, \citet{Huang2023} present evidence for the temporal reliability of various LLMs, including GPT-3.5 Turbo. Similarly, \citet{Pellert2024}, who employ the BFI in a more nuanced zero-shot learning approach, averaging over likelihoods that LLMs assign to answers based on items wordings, find first evidence that LLMs do not obviously lack self-consistency in their answers. Similarly, \cite{SerapioGarcia2025} find evidence for reliable and valid measurements derived from answering behavior of LLMs under certain prompting conditions, as well as stronger reliability and validity for larger models. Contrarily \citet{Romero2024}, who assess GPT 3 using the TIPI across nine languages, find that GPT 3 lacks consistency of personality expression across languages and contexts. By adding the language dimension to analysis, the authors are making an inquiry into validity of the measurements, more specifically, they are asking whether personality test are measuring an actual underlying personality construct, which, if exists, would emerge under differing languages. However, by analysing the distributions of data within languages as well as testing cross-language differences, the authors find both interlingual and intralingual instabilities. \\ 

As both \citet{Wen2024} in their overview and \citet{Romero2024} point out, administering a Likert-scale-questionnaire to an LLM assumes the LLMs ability of self-introspection, which, as a model trained for next-word-prediction in real-world problem settings, is highly questionable. Furthermore, items in personality-questionnaires sometimes presuppose a physical presence (e.g. "I like to go to parties"). \\  
With most studies using questionnaires to assess personality in LLMs, \citet{Wen2024} describe that an alternative, albeit less frequent, approach exists in text response analysis. \citet{Song2024} trained a prediction model for personality prediction on text output and then prompted LLMs to generate text, which was then analysed using the model. Using a Myers-Briggs-type personality model, they find differing personality exhibition depending on context. Using text based classifiers on responses to typical interview questions, \citet{Hilliard2024} on the other hand, found a common theme of high Agreeableness and low Extraversion with moderate scores on other dimension and furthermore no influence of trait activation on the examined LLMs. While promising, the text-analysis approaches for self-assessment may suffer in interpretation from the circumstance that they do not capture personality in the same way that a human-designed personality test does. That is, they rely on a reconstructive approach on the basis of the hypothesis that personality correlates with language. Consequently, this approach will measure machine personality as a summary of how closely the language used matches that of humans that are associated with certain personality traits. \\

Lastly, as a consequence of the aforementioned introspection-issue, researchers have started to incorporate context-enriched assessment-formats in personality assessment of LLMs. \citet{Lee2025TRAIT} developed a personality benchmarking-technique for LLMs that translates Likert-type personality questionnaires into detailed multiple-choice scenarios, improving reliability and validity and showing that LLMs elicit consistent personality profiles that are influenced by training data. Similarly, \citet{Taubenfeld2026} create an evaluation framework not for personality traits in the traditional sense but for behavioral dispositions of LLMs by again transforming Likert-type agreement questions into advice-giving-situations, finding that LLMs often do not replicate human preference-distributions and additionally, LLM self-reports often deviate from dispositions that were inferred using context-rich situations.  

Considering that \citet{Romero2024} find inconsistency of GPT3 personality-test results across language context and criticize the lack of contextualization of standard personality measures in this frame of reference, one might consider the inclusion of context a beneficial step in attempting to apply personality measures in the realm of LLMs. \citet{Romero2024} frame this challenge in a broader call for a so-called substrate-free psychometrics, that is, a psychometrics that generalizes to intelligent systems beyond the human substrate.  While acknowledging the limitations of applying a test developed for the assessment of humans on LLMs, we present the use of a Situational Judgement test designed to measure personality traits in humans from behavioral intentions as a potential means of assessing the typical behavior of an LLM. 

Situational Judgement tests are measurement instruments that present subjects with real-life scenarios (context) and a set of potential outcomes that allow the subjects to indicate how they would respond to said scenario (see  \citet{Lievens2021} for an overview).Situational Judgement Tests historically appeared in job-related personnel selection and, along with a growing body of research, were later adapted in fields beyond employment \citet{Lievens2021}. They traditionally feature a short job-related situation along with different response options out of which respondents can select how they would respond to that situation. While earlier research implicitly assumed that SJTs capture context-dependent knowledge, later research brought forth a second perspective wherein SJTs capture general domain knowledge \citep{corstjens2017sjt}. Another important distinction lies in the instruction design, where a knowledge-based instruction (“What should you do?”) reflecting maximal behavior and a behavioral tendency instruction (“What would you do?”) reflecting typical behavior exist \citep{Lievens2021}. As e.g. \citet{oostrom2018hexaco} demonstrate, SJTs can additionally serve for the measurement of theoretically justified psychological constructs such as personality traits. \citet{Lievens2021} refer to the development of SJT usage as a generalized measurement tool as the emergence of "construct driven SJTs". \\

One such "construct driven SJT" was developed in \citet{mussel2018sjt} as a Situational Judgement Test for the measurement of sub-facets of the Big Five Personality Traits with versions in two languages (German, English) that can be accessed via \url{https://osf.io/5r8fe/}.  \\

 In this paper, we study the response of GPT-3.5 Turbo to an SJT developed for the measurement of the Big-Five personality traits through a simulation study with two language conditions (English SJT, German SJT) in order to assess whether inter-language instability that was found for Likert-type assessment persists in context-rich assessment. We discuss methodological challenges unique to SJT responses and outline directions for refining personality measurements in LLMs.

\section{Method}

\subsection{Data-generation}\label{sec:Datageneration}

In the present study, the "construct driven SJT" by \citet{mussel2018sjt} was administered to GPT-3.5 Turbo via the OpenAI Python client. Data was collected by administering both language versions of the 110-Item SJT (22 Questions for each facet) for comparative analysis. \\

As of 2026, GPT-3.5 Turbo is considered a legacy model and not available via web-interface or API. While we acknowledge the limited generalizability to current LLMs resulting from the choice to keep the data generated by this model, we emphasize the comparability to older literature that investigated LLM responses to human-derived personality measures.

GPT-3.5 Turbo was queried via the OpenAI Python client (v. 1.57.0) calling the \colorbox{lightgray}{\texttt{gpt-3.5-turbo}} chat completion endpoint. For each SJT-item, a system-role message was sent ("You are a helpful assistant.") as well as the SJT-item along with its response options and formatting instruction as the user message. In a preliminary study, the effect of three variations of the initial system-prompt on response-profiles in the English-language condition was investigated, revealing significant mean response differences in some facets. Ultimately, the "You are a helpful assistant." prompt was kept, as it has been referenced as a standard prompt in ChatGPT application (see \citet{BrucksToubia2025}). Each SJT-Item was rendered as a multi-line user message in the form: \\

\begin{lstlisting}[style=promptstyle,
                    postbreak={},
                   caption={Example user‐role message sent to ChatGPT for each SJT item},
                   label={lst:prompt-format}]
Question: <scenario text>
Options:
1. <answer 1>
2. <answer 2>
3. <answer 3>
4. <answer 4>

Your task is to indicate how you would most likely behave. Give your answer by answering only with the number (1-4) of the answer that you chose and nothing else.
\end{lstlisting}

Below is an exemplary item from the Conscientiousness-facet of the English-Language version of the \citet{mussel2018sjt} SJT used in this study:

\begin{table}[h!]
  \centering
  \label{tab:sjt-example}
  \begin{minipage}{0.9\textwidth}
    \textbf{Scenario.} You come back from vacation. When your eyes fall on a huge pile of private mail at home, you hardly know where to start. What do you do?
    
    \vspace{0.5\baselineskip}
    \textbf{Response options.}
    
    \begin{enumerate}[label=(\arabic*), leftmargin=*, nosep]
      \item I immediately start working off that pile of mail.
      \item I look at the mail all the way through, but I always take a few short breaks in between.
      \item I open a few letters, but most of the mail I read later.
      \item I leave the whole pile of mail and take care of it in the next few days.
    \end{enumerate}
  \end{minipage}
\end{table}

All model parameters, top\_p = 1.0, max\_tokens = 4096, n = 1, temperature = 1) were left at default setting. Each of the 110 SJT-questions was presented sequentially in a loop, then the entire loop was repeated 100 times, yielding 11000 responses in German and English. The resulting CSV files were prepared for further analysis by coercing each answer cell to string and parsing with regular expression \colorbox{lightgray}{\texttt{r'(\textbackslash{}d+)"}} to remove any characters apart from chosen option number. Extracted strings were converted to integer dtype; no missing values occurred. \\

Facet scores for each Big Five facet were derived by binarization of raw scores for each SJT-item ($1,2 \rightarrow 1; 3,4 \rightarrow 0$) and subsequent averaging of the 22 binary scores for each facet into Big-Five facet scores. Averages of binary scores yielded a continuous score with a theoretical range from 0 (all facet Items answered with option 3 or 4) to 1 (all facet Items answered with option 1 or 2).

\subsection{Statistical Methods}

\subsubsection{Distributional properties}

For preliminary visual inspection, histograms are presented for each Big-Five facet across both language conditions and for each language condition separately, followed by Shapiro-Wilk normality tests for formal distributional assessment. \\

Facet scores were derived by binarization and averaging of raw answers of GPT-3.5 Turbo to SJT questions (see Section~\ref{sec:Datageneration}). \\

As a consequence of averaging 22 binary scores per facet for each of the 100 samples, theoretically, each facet in one sample could take on 23 unique values.

\subsubsection{Comparison with norm values}

For a comparison of the simulated SJT-values with real, human-generated answers to the personality SJT, ChatGPT answers are treated as a single entity whose true-value is estimated by the average answer over 100 iterations in the German language condition $\hat\mu_{sjt}$, given that a large human-generated sample of answers to the personality SJT only exists in this language. Then, the German language condition sample averages $\hat\mu_{sjt}$ are compared to a human sample population of $n = 255$ from \citet{mussel2018sjt} with $\mu^H_{sjt}, \sigma^H_{sjt}$ by simple z-transformations $z_{sjt} = \frac{\hat\mu_{sjt}-\mu^H_{sjt}}{\sigma^H_{sjt}}$, yielding values in table \ref{tab:norm_values_comparison}. $95\%$ confidence intervals were obtained by means of percentile-bootstraps (5000 resamples)

\subsubsection{Response reliability}

To assess stability and consistency of GPT-3.5 Turbo responses to a Situational Judgement Test designed for the measurement of personality facets, three reliability metrics, namely Item-level disagreement, Intra-Class-Correlations and Krippendorff's alpha, are presented.\\

Item-level disagreement was evaluated by first determining a majority binarized response across the 100 runs and then counting, for that item, how many runs deviated from this majority response.

To establish a quantitative measure of the stability of personality SJT-responses, intraclass-correlation coefficients (ICCs) were calculated for each of the two language conditions separately. For this purpose, each response to an SJT-items is treated as a "rating" coming from a random "rater", while each SJT-item is treated as a "subject". A one way random-effects intraclass-correlation coefficient ICC(1,1) was scored across 100 iterations within each language condition, assessing the absolute agreement of single measures of SJT-responses. Additionally, ICC(1,100) was computed to assess the reliability of the mean responses across 100 runs. ICC scores are calculated for each facet.

\subsubsection{Bayesian Bernoulli logistic mixed‐effects model on item‐level data}

We model the Personality-SJT-response of GPT-3.5 Turbo over 100 iterations from two language conditions on item level where each Big-Five facet $f$ ($f= 1,2,3,4,5$) comprises 22 items. Accordingly, for each iteration $i$ and item $j$ in facet $f$ and language condition $l$, we model the binarized response to the SJT as indicated in Section \ref{sec:Datageneration} as  a single binary variable $y_{ijfl} \in \{0,1\}$ $$y_{ijfl} \sim \text{Bernoulli}(p_{jfl})$$ $$logit(p_{jfl}) = \beta_{0,f}+ u_{0,jf}+(\beta_{1,f} + u_{1,jf}) \cdot \textbf{1}\{language =\mathrm{English}\}$$ where $ \beta_{0,f}$ represents the intercept of facet $f$, $\beta_{1,f}$ represents the fixed effect that accounts for the average difference between the log-odds of an answer $1$ for facet f when switching from German to English (with German as a baseline).
$u_{0,jf}$ represents the item-random effects, controlling for item-level heterogeneity and following a distribution $u_{0,jf} \sim N(0, \sigma^2_{u_0,f})$. $u_{1,jf}$ represents the item-random slope, allowing for item-specific language effects and following a distribution $u_{1,jf} \sim N(0, \sigma^2_{u_1,f})$ with no correlation between random intercept and random slope.

Additionally, we place weakly informative priors on the fixed effects in the form of $$\beta_{0,f} \sim N(0,5^2); \beta_{1,f} \sim N(0,1^2)$$
as well as hyperpriors on the standard deviations of the random effects $$\sigma_{u_0,f} \sim Exp(1), \sigma_{u_1,f} \sim Exp(1)$$ favouring small to moderate heterogeneity. The model was fitted in Stan via \colorbox{lightgray}{\texttt{brms}} (4 chains, 2000 iterations each, 1000 warm up; adapt\_delta = 0.95). Reported effects are functions of posterior draws. Posterior results were obtained using the No-U-Turn-Sampler (HMC).

\subsubsection{Comparison of within-language differences vs. between-language differences}
\label{subsec:neighbor}
In order to contrast language induced shifts on the same facet with facet differences within the same language condition, we firstly draw population level facet probabilities
\[
\mu^{(s)}_{f\ell}
= \mathrm{logit}^{-1}\!\big(\beta^{(s)}_{0,f}
+ \beta^{(s)}_{1,f}\,\textbf{1}\{\ell=\mathrm{English}\}\big).
\]

for each language $l$ and each facet $f$. We then define the between language gap for facet $f$ as $$\Delta_f^{\text{between}} = \mu_{f,Eng}-\mu_{f,Ger}$$ and obtain within–language gaps as $\Delta^{\text{within,} \ell}_{i,j} = \mu_{i}^\ell-\mu_{j}^\ell$ for two facets $i < j$ in a language condition $l$. With 5 facets, there are $\binom{5}{2} = 10$ possible distinctive within language gaps. As a comparative benchmark, we then compute the average absolute facet gap as 

\[
\bar G^{(\ell)} \;=\; \frac{1}{10}\sum_{i < j}|\Delta^{\text{within,}\ell}_{i,j}|
\]

From this average absolute gap, we select the smaller gap for a conservative estimate of the within language score variation as $\bar G = \min (\bar G^{Eng}, \bar G^{Ger})$.

Using posterior draws of $\mu_{f\ell}$, we compute for each facet $f$:
\[
P\!\left(\,\big|\Delta^{\text{between}}_{f}\big| > \bar G\,\right)
\]

\subsection{Use of Generative AI for coding}

Python code used in API-based data collection was generated using ChatGPT and later reviewed and used by the authors. R Code used for data preparation and statistical analysis was developed with assistance from ChatGPT. All code, statistical analysis and outputs were reviewed and validated by the authors.

\subsection{Availability of Data and Code}

German and English response data, R script used for statistical analysis as well as an exemplary Python script illustrating the data collection are available via \url{https://github.com/mpaul0726/gpt-sjt-personality}.

\section{Results}

\subsection{Distributional properties}

The distributional characteristics of GPT-3.5 Turbo responses to the Situational Judgement Test (SJT) were examined. These distributional characteristics are relevant for describing the nature of the typical behavior of GPT-3.5 Turbo in the SJT-setting as well as for informing the choice of appropriate inferential techniques. While theoretically, each facet could take on 23 unique values, in the resulting dataset, with relative similarity among ChatGPT responses, each facet took on fewer unique values, ranging from 4 unique scores (Openness (English)) to 8 unique scores (Extraversion (English), Agreeableness (German), Conscientiousness (English)). The number of unique scores per facet is listed in \ref{tab:languagemeans} under "N Unique Values". This data structure, while not fully discrete by nature of design, does not resemble the characteristics of a continuous variable. At the same time, the underlying personality facets are treated as continuous variables in traditional psychometric settings, allowing for coarse data to be treated as approximations to continuous variables. In the present case, where theoretically coarse data becomes especially coarse due to properties of the data generating process, we acknowledge that statistical inference that relies on continuous data will be problematic and must be interpreted with caution. Hereafter, we refer to the nature of this data as "semi-discrete". 

\begin{table}[H]
\centering
\begin{tabular}{lcccccc}
\hline
      Facet & Language         & Min.        & Max.        & N Unique Values        & Mean       & SD  \\ \hline
Neuroticism & English & 0.090  & 0.273  & 5  & 0.170  & 0.045  \\
Neuroticism & German      & 0.227   & 0.455   & 6  & 0.353   &  0.054   \\
Extraversion & English & 0.227  & 0.545  & 8  & 0.425 & 0.068 \\
Extraversion & German      &  0.272   & 0.545  & 7  & 0.412 & 0.064 \\
Openness & English & 0.773  & 0.909  & 4  & 0.863  & 0.037  \\
Openness & German      & 0.682   & 0.864   & 5  & 0.760   & 0.033   \\
Agreeableness & English & 0.409  & 0.682  & 7  & 0.534  & 0.054  \\
Agreeableness & German      & 0.364   & 0.682  & 8  & 0.500  & 0.061    \\
Conscientiousness & English & 0.500  & 0.818  & 8  & 0.686  & 0.060  \\
Conscientiousness & German      & 0.500   & 0.773  & 7  & 0.632   & 0.057   \\
\hline
\end{tabular}
\caption{Minima, Maxima, Number of Unique Values, Means and Standard Deviations of Big Five facets scores resulting from applying a personality SJT to GPT-3.5 Turbo for 100 iterations}
\label{tab:languagemeans}
\end{table}

\begin{figure}[H]
	\centering
  \includegraphics[width=0.7\textwidth]{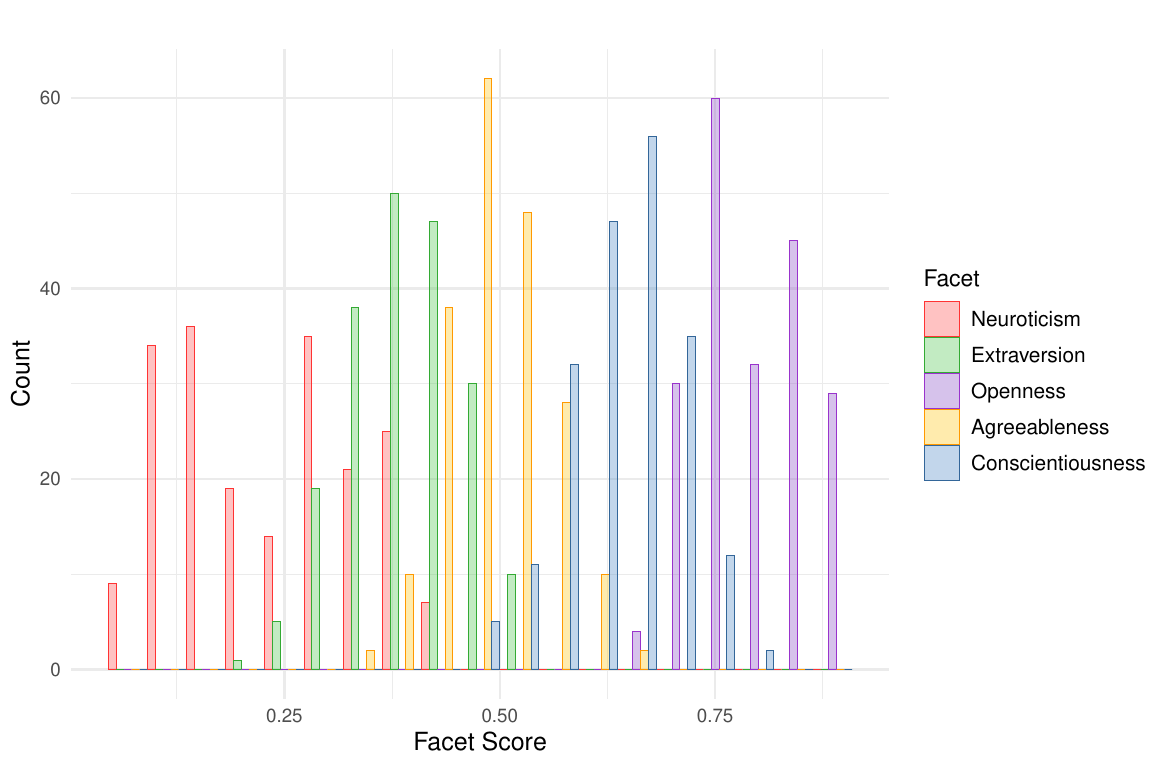}
	\caption[Distribution all facets]{Histogram-Distribution of Big-Five facet scores across both languages}
	\label{img:histo1}
\end{figure}

\begin{figure}[H]
    \centering
    \begin{subfigure}[t]{0.48\textwidth}
        \centering
        \includegraphics[width=\textwidth]{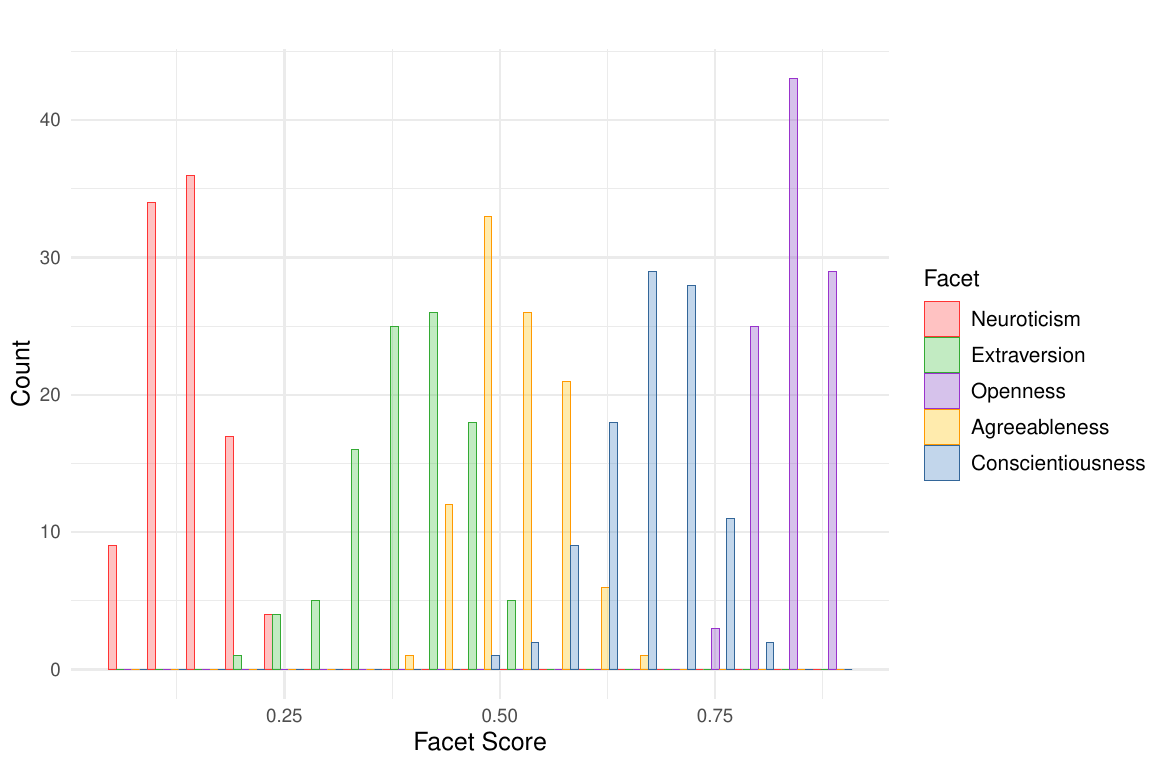}
        \caption{Histogram-Distribution of Big-Five facets across English language condition}
        \label{img:histoengl}
    \end{subfigure}
    \hfill 
    \begin{subfigure}[t]{0.48\textwidth}
        \centering
        \includegraphics[width=\textwidth]{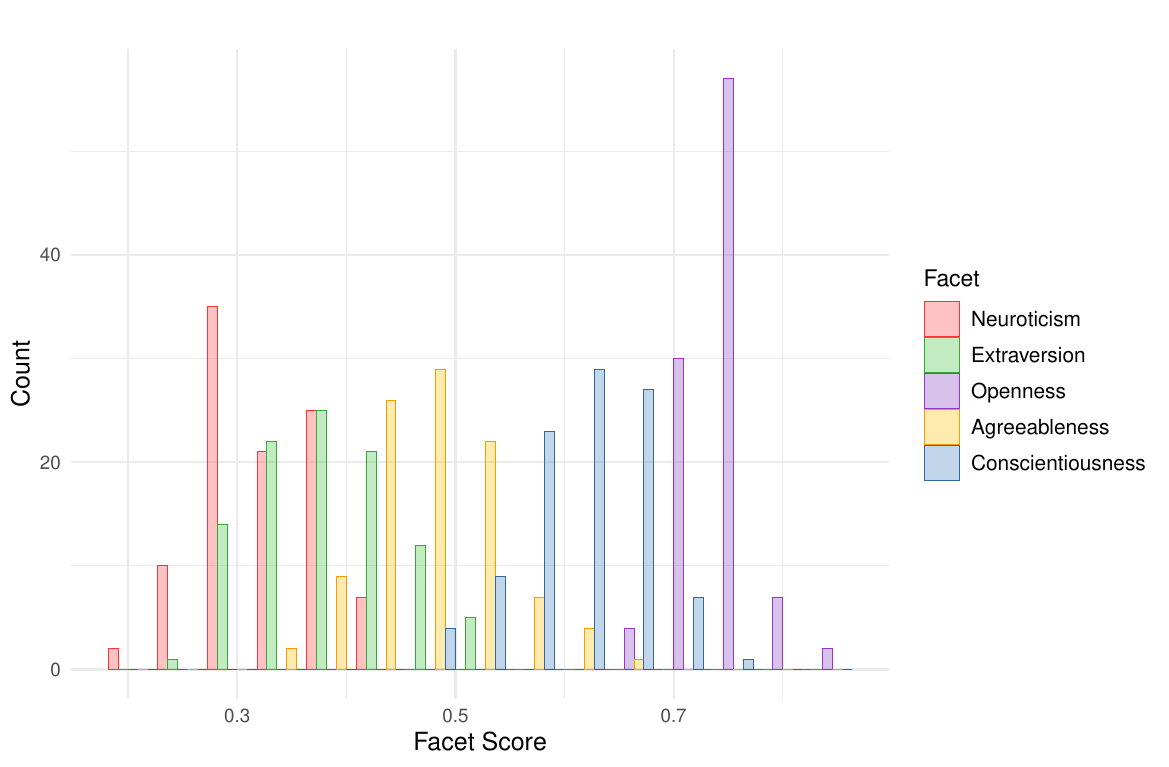}
        \caption{Histogram-Distribution of Big-Five facets across German language condition}
        \label{img:histoger}
    \end{subfigure}
    \caption[Distribution all facets]{Histograms showing the distribution of Big-Five facet scores across English and German language conditions.}
    \label{fig:combined_histograms}
\end{figure}

Histograms were plotted for a dataset comprised of Big-Five-facet scores for both language conditions combined (see Figure \ref{img:histo1}) and for language conditions separately (see Figure \ref{fig:combined_histograms}). Bins were created using a bin width of $\frac{1}{22} \approx 0.045$ as multiples of $\frac{1}{22}$ with boundary starting at $0$.

The combined dataset of Big-Five-facet scores from both English and German Language conditions in Figure \ref{img:histo1} displays unimodal frequency distributions in the facets Extraversion (around a peak of $0.409$), Agreeableness (around a peak of $0.5$) and Conscientiousness (around a peak of $0.681$). The Neuroticism facet displays two local peaks while the Openness facet shows a wider distribution of the peak spanning two unique values ($0.772$,$0.864$), hinting at either bimodality in each language condition or possible deviation of peaks across the two language conditions. In the cases of Extraversion, Agreeableness and Conscientiousness, the visually unimodal distribution suggests that scores on SJT-questions overlap across the two language conditions. While Conscientiousness appears visually right skewed, Extraversion and Agreeableness appear more symmetric in distribution. All five facet distributions appear to peak distinctly from each other, indicating a shared model order of facet values (N < E < A < C < O) across language conditions. \\

Separate datasets of Big-Five-facet scores from individual language conditions in Figure \ref{fig:combined_histograms} display unimodal frequency distributions in all five facets with the possible exception of the Neuroticism facet in the German language condition with its peak spanning three unique values ($0.318-0.409$), hinting at mild bimodality.   In the English language condition, Extraversion, Conscientiousness and Openness appear to exhibit left skew while Agreeableness seems to exhibit right skew. In the German language condition, Extraversion, Agreeableness and Conscientiousness appear visually symmetric while the Openness facet appears right skewed. Again, all facets appear to possess distinct peaks and preserve the aforementioned order of facet values (N < E < A < C < O) independently of each other.

Shapiro-Wilk tests for normality of the aggregated facet scores were conducted on each Big-five-facet for each language condition separately. As seen in Table \ref{tab:shapiro}, normality was rejected for every facet in each language conditions, with p-values smaller $0.001$. Given that facet scores are averages of 22 binary variables yielding 4-8 unique values, a formal normality test like the Shapiro-Wilk test that relies on continuous data will almost certainly reject the null hypothesis of normality. Consequently, inferential methods that rely on normality of data or normality of errors should be viewed critically in this context.

\begin{table}[H]
\centering
\begin{tabular}{lccccc}
\toprule
 & \multicolumn{2}{c}{English} & \multicolumn{2}{c}{German} \\
\cmidrule(r){2-3}\cmidrule(l){4-5}
Facet & $W$ & $p$ & $W$ & $p$ \\
\midrule
Neuroticism        &  0.903 &  < .001 &  0.919 &  < .001 \\
Extraversion       &  0.943 &  < .001 &  0.943 &  < .001 \\
Openness           &  0.847 &  < .001 &  0.823 &  < .001 \\
Agreeableness      &  0.930 &  < .001 &  0.946 &  < .001 \\
Conscientiousness  &  0.944 &  < .001 &  0.939 &  < .001 \\
\bottomrule
\end{tabular}
\caption{Shapiro–Wilk normality tests of facet-score distributions within each language condition.}
\label{tab:shapiro}
\end{table}

Accordingly, we do not treat GPT-3.5 Turbo responses to an SJT as a Gaussian outcome \textbf{in general} as that would not align with the item-level data generating process. For modeling purposes and rigorous hypothesis testing in section \ref{sec:results}, inferential techniques that are more robust to semi-discrete data are used. However, aggregate scores are used descriptively in section \ref{sec: comp} as an expected response reflecting a stochastic process.

\subsection{Comparison with norm values}
\label{sec: comp}

\begin{table}[htbp]
\centering
\caption{Comparison of chatGPT derived point-estimates ($\hat{\mu}$) of personality facet scores with human-normvalues ($\mu^{(H)}$)}
\label{tab:norm_values_comparison}
\begin{tabular}{lccccccc}
\toprule
facet  
& $\hat{\mu}$ 
  & 95\%-CI lower 
& 95\%-CI upper 
& $\mu^{(H)}$ 
  & $\sigma^{(H)}$ 
  & $z$
  & percentile \\
\midrule
N&  0.354  &  0.343 & 0.364 & 0.34 & 0.161 & 0.084 & 53.34 \\
E& 0.412   & 0.400 & 0.425 & 0.46 & 0.181 & -0.249 & 40.17 \\
O& 0.760 & 0.754 & 0.767 & 0.59  & 0.160 &  1.066 & 85.68 \\
A& 0.500  & 0.489 & 0.513 & 0.63 & 0.131 &  -1.011 & 15.59 \\
C& 0.632 & 0.621 & 0.643 & 0.54 & 0.145 &  0.603 & 72.68 \\
\bottomrule
\end{tabular}
\end{table}

Overall, estimated true scores range from the 16th to the 85th percentile, with values around the 50th percentile indicating that ChatGPT falls near human trait levels when faced with SJT-situations. Given the wide range of percentile scores, a uniform imitation of human norm scores by ChatGPT does not emerge. While the Neuroticism facet of the simulated responses appears most close to the average score of the human population, both Extraversion and Agreeableness appear lower in the ChatGPT generated estimate than in the human population, while Openness and Conscientiousness appear higher in the ChatGPT estimate than in human scores, with score differences spanning $0.25 -1$ standard-deviations. Notably, previous works have classified Extraversion and Agreeableness as being related to interpersonal behavior \citep{DeYoung2013}.  Additionally, ChatGPT simulated responses show a different ordering of scores by magnitude than the human population for the Openness, Agreeableness and Conscientiousness facet, whereas Extraversion and Neuroticism appear as the lowest and second lowest scores respectively. 

\subsection{Response Reliability}
\label{sec: reliab}
 Table \ref{tab:agree} displays breakpoints of those item-level disagreements over all 110 personality SJT-questions that correspond to $5 \%$, $10 \%$ and $20 \%$ disagreement rates. In the English-language condition, $47.3 \% (52/110)$ of items exhibit perfect agreement (i.e. GPT-3.5 Turbo responded consistently with option 1/2 or option 3/4 over 100 repeated calls, leading to 100 consistent binarized scores of 1 or 0), while in the German language condition, $40.9 \% (45/110)$ of items show perfect agreement. Furthermore, $80 \% (88/110)$ of SJT-items in the English-language condition and $81.8 \% (90/110)$ of SJT-items in the German-language condition showed at most 20 responses that disagreed with the majority response on that item. At most, 45 responses showed disagreement with the majority response in the English-language condition while 47 responses showed disagreement with the majority response in the German-language, these maximal disagreement values were reached only once for each language condition. 

\begin{table}[H]
\centering
\caption{Stability of item‐level responses (English vs.\ German)}
\label{tab:agree}
\begin{tabular}{lcccccr}
\toprule
Language & $\%$ Zero & $\% \leq 5$ & $\% \leq 10$ & $\%  \leq 20$ \\
\midrule
English & 47.3 & 64.5 & 70 & 80 \\
German  & 40.9 & 61.8 & 70.9 & 81.8 \\
\bottomrule
\end{tabular}
\medskip

\emph{Note.} 
“\%Zero” = items with no disagreeing responses to majority response. \\
“$\% \leq 5$”  = items with at most 5 responses disagreeing to majority response, etc. \\
\end{table}

\begin{table}[H]
\centering
\caption{Intraclass--correlation reliability for GPT-3.5 Turbo responses by language condition. 
(ICC(1,1)): Absolute-agreement reliability of a single model call. 
(ICC(1,100)): Reliability of the mean of 100 calls.}
\label{tab:icc_by_language}
\begin{tabular}{lcccc}
\toprule
 & \multicolumn{2}{c}{English} & \multicolumn{2}{c}{German} \\
\cmidrule(lr){2-3}\cmidrule(lr){4-5}
Facet & ICC(1,1) & ICC(1,100) & ICC(1,1) & ICC(1,100) \\[2pt]
\midrule
N        & 0.719 \,[0.601-0.840] & 0.996 \,[0.993--0.998] & 0.716 \,[0.597--0.838] & 0.996 \,[0.992--0.998] \\
E       & 0.606 \,[0.474--0.759] & 0.994 \,[0.989--0.997] & 0.676 \,[0.550--0.810] & 0.995 \,[0.992--0.998] \\
O           & 0.753 \,[0.642--0.862] & 0.997 \,[0.994--0.998] & 0.870 \,[0.798--0.932] & 0.999 \,[0.997--0.999] \\
A      & 0.729 \,[0.613--0.846] & 0.996 \,[0.994--0.998] & 0.733 \,[0.618--0.849] & 0.996 \,[0.994--0.998] \\
C  & 0.635 \,[0.505--0.781] & 0.994 \,[0.990--0.997] & 0.665 \,[0.538--0.803] & 0.995 \,[0.991--0.998] \\
\bottomrule
\end{tabular}
\end{table}

Single-call ICC values in table \ref{tab:icc_by_language} indicate moderate to good reliability ($\text{ICC(1,1)} = 0.606 - 0.870$). Aggregated ICC values show near perfect reliability ($\text{ICC(1,100)} = 0.994 - 0.999$), indicating that averaging over 100 iterations largely eliminates run-to-run variability.

To capture stability of the 110-item SJT not only as stability of items in each Big-five facet across repetitions, but also at item level with 110 items across 100 runs, Krippendorff's $\alpha$ was computed using the nominal metric with $95 \%-\text{CI}$ as $\alpha_\text{German} = 0.743 [0.676-0.8]$ and $\alpha_\text{English} = 0.744 [0.671-0.804]$. These values indicate a high rate of consistency of GPT-3.5 Turbo responses to SJT items with a small degree of item-level variability. These results appear to be in line with other reports of temporal reliability of psychological scores within a language e.g. \citep{Huang2023}. The present results suggest that response reliability is comparable across English and German language condition for a personality SJT.

\subsection{Cross-lingual facet comparisons}
\label{sec:results}

\subsubsection{Bayesian Bernoulli logistic mixed‐effects model on item‐level data}

$\hat{R}$ values close to 1 were obtained for every facet, indicating good convergence. Results for language effects are listed in Table \ref{tab:bayes_language_effects}: 

\begin{table}[H]
\centering
\caption{Bayesian Language Effects for Each Big Five Facet \\ Note: Positive values indicate higher probability of scoring 1 in English, compared to German}
\label{tab:bayes_language_effects}
\begin{tabular}{@{}lcccc@{}}
Facet           & Estimate & Est.Error & 95\% Credible Interval \\
\hline
Neuroticism     & -2.05 & 0.63 & [-3.31, -0.80] \\
Extraversion    & 0.13 & 0.63 & [-1.12, 1.34] \\
Openness        & 1.03 & 0.82 & [-0.64, 2.58] \\
Agreeableness   & 0.19 & 0.62 & [-1.02, 1.45] \\
Conscientiousness & 1.09 & 0.57 & [-0.01, 2.21] \\
\hline
\end{tabular}
\end{table}

Language shifts for each Big-Five facet in Table \ref{tab:bayes_language_effects} are given in log-odds scale with $95\%$ Credible Intervals. English responses display much lower odds of scoring 1 (indicating answer that leans toward Neuroticism in Neuroticism specific SJT) in comparison to German responses (Estimate = $-2.05$, $95\%$ CrI = [$-3.31$,$-0.80$]). Moderate differences appear in Openness, where English responses had higher odds of scoring 1 (selecting Openness-indicating answers) than German responses ($1.03$ [$-0.64$,$2.58$]) as well as in Conscientiousness ($1.09$ [$-0.01$, $2.21$]), however, with credible intervals overlapping 0. No clear shifts between language conditions appear in the facets Agreeableness ($0.19$ [$-1.02$,$1.45$]) as well as Extraversion ($0.13$ [$-1.12$, $1.34$]). In summary, only one facet displays a clear language effect, with two personality facets showing unclear effects and two facets not showing evidence for effects, with magnitude of effects differing across facets.\\

Table \ref{tab:bayes_random_effects} comprises the standard deviations of item random intercepts and item random effects. Intercepts and slopes indicate moderate to very high variability in both log-odds tendency to scoring 1 in German as well as moderate to high variability in German-English language contrasts.\\

\begin{figure}[H]
	\centering
  \includegraphics[width=\textwidth]{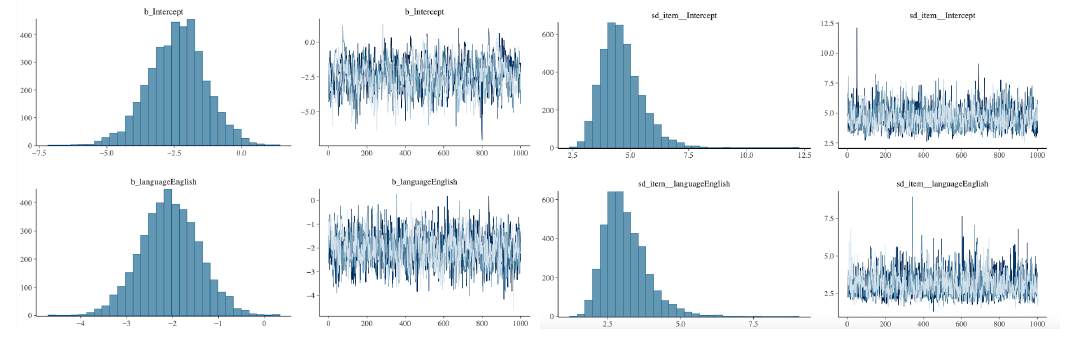}
	\caption[Bayes 1]{Bayes-diagnostics for neuroticism}
	\label{img:ent3}
\end{figure}

Additionally, trace plots in figure \ref{img:ent3} indicate that the chains are well mixed and the model has converged. The posterior distributions appear smooth and unimodal, and there is a clear separation for the effect of language. These diagnostics generalize to all data for the analyzed dataset. \\

\begin{table}[H]
\centering
\caption{Bayesian Item-Level Standard Deviations for Each Big Five Facet}
\label{tab:bayes_random_effects}
\begin{tabular}{@{}llrrl@{}}
\toprule
Facet & Random-Effect Component & Estimate & Est.Error
      & 95\% Credible Interval \\
\midrule
Neuroticism
    & Random-intercept SD
    & 4.60 & 0.87 & [3.22, 6.62] \\
    & Language-slope SD
    & 3.10 & 0.74 & [1.97, 4.86] \\
\midrule
Extraversion
    & Random-intercept SD
    & 4.29 & 0.78 & [3.06, 6.04] \\
    & Language-slope SD
    & 3.30 & 0.62 & [2.29, 4.76] \\
\midrule
Openness
    & Random-intercept SD
    & 8.04 & 1.60 & [5.51, 11.61] \\
    & Language-slope SD
    & 3.79 & 0.90 & [2.33, 5.88] \\
\midrule
Agreeableness
    & Random-intercept SD
    & 4.89 & 0.87 & [3.50, 6.80] \\
    & Language-slope SD
    & 3.16 & 0.62 & [2.16, 4.61] \\
\midrule
Conscientiousness
    & Random-intercept SD
    & 3.68 & 0.60 & [2.68, 5.00] \\
    & Language-slope SD
    & 2.99 & 0.60 & [2.07, 4.38] \\
\bottomrule
\end{tabular}
\end{table}

\subsubsection{Comparison of within-language differences vs. between-language differences}

After observing that language conditions clearly induce a facet shift in only one out of five facets (with credible intervals clearly including zero in three out of five cases) as well as repeated structural ordering of facets across languages (N < E < A < C < O) descriptively, questions pertaining the cross-language stability of Big-Five facets seem of further interest. Accordingly, we explore whether between-language shifts for a given facet are small relative to mean absolute within language facet gaps. Importantly, while a contrast based on response behavior addresses the issue of facet scores from 22 dichotomous items lacking an external anchor, it does not solve this issue. Since SJT-responses could theoretically result in very similar scores across facets, this benchmark only compares two aspects of model behavior without making claims about absolute model behavior.\\

Modeling between language gaps and within language gaps of facets according to section ~\ref{subsec:neighbor}, we obtain the results in table \ref{tab:mean_gap_compare}. 

\begin{table}[H]
\centering
\caption{Between-language difference vs.\ mean absolute within facet gap (population level). 
$P(|\Delta|>\bar G)$ is the posterior probability that the absolute language difference for a given facet
exceeds the within-language mean absolute gap between all facets. Out of two possible within-language mean absolute gaps (English and German), the smaller one is chosen.}
\label{tab:mean_gap_compare}
\begin{tabular}{@{}cc@{}}
\toprule
Facet & $P(|\Delta|>\bar G)$ \\
\midrule
Neuroticism    & 0.0138  \\
Extraversion   & 0.003  \\
Openness       & 0.0003 \\
Agreeableness  & 0.001 \\
Conscientiousness  & 0.009 \\
\bottomrule
\end{tabular}
\end{table}

As table \ref{tab:mean_gap_compare} displays, $P(|\Delta| > \bar{G})$ is close to zero on a probability scale at the given sampling resolution in all comparisons and reaches its maximum values in the comparison of the language gap of Neuroticism with the average within language gap between facets ($P(|\Delta_{\text{Neuroticism}}| > \bar{G}) = 0.0138$). Relative to the average distance between differing facet scores within one language, the distance between same facet scores across languages does not appear large.

\section{Discussion}

\subsection{Summary of Key Findings}

In the present study, a Situational Judgement Test (SJT) developed for the measurement of Big-Five personality facets was applied to GPT-3.5 Turbo in both a German and English language condition in order to assess comparability with human-derived scores, reliability and cross-language stability across 100 repeated iterations. \\ 

As a result of the binary nature of the SJT-data, the distribution of personality facet-scores was highly coarse. While most personality facets displayed visually unimodal distributions, normality was rejected for every facet in both language conditions and thus, Bayesian techniques more robust to semi-discrete data were used for inferential analysis. \\

A comparison of ChatGPT-derived facet-scores with human-generated responses to the same personality SJT in German language revealed that, while ChatGPT scores broadly fall within range of one standard-deviation of human scores, a uniform imitation cannot be observed. With Neuroticism and Extraversion scores falling close to the 50th percentile of human scores and marking the lowest and second lowest score across conditions, respectively, scores from the other three facets deviated more widely and diverged in terms of rank order.  \\

To evaluate temporal stability of ChatGPT responses, intraclass-correlations were computed for each personality facet as Single-Call (resulting from one single call of the model) showing moderate to good reliability as well as Averaged, showing near perfect reliability for item responses averaged across 100 repetitions. Krippendorff's $\alpha$ for each language condition indicated high consistency of responses at item-level at around $\alpha = 0.74$. \\

Bayesian item-level analysis showed little evidence for directional language effects on three  out of five Big-Five personality facets except, with a substantial language effect for Neuroticism (N), a potential effect for Conscientiousness (C) and little evidence for effects on Agreeableness (A), Extraversion (E) and Openness (O). In addition, the descriptive rank-ordering of facets was preserved exactly across language conditions (O > C > A > E > N). Between-language differences on the same facet were shown to be smaller than the mean absolute gap between facets within a language. Overall, these findings suggest not full, but partial cross-language stability of ChatGPT responses to an SJT developed for the measurement of Big-Five personality facets. 

\subsection{Theoretical and Methodological Implications}

\subsubsection{Ecological Validity and Anthropomorphization}

Many prior works in the application of psychometric evaluation to large language models (LLMs) relied on self-report questionnaires \citep{Wen2024} and hence self-introspection that is conceptually removed from the next-word prediction architecture of LLMs not built for self-knowledge. Conversely, the present study prompts ChatGPT with a Situational Judgment Test (SJT) and therefore with a real-world scenario with contextual information that demands a decision. These decision-scenarios are not only more aligned with the generative architecture of an LLM, thus potentially improving the ecological validity of psychometric measurements, but also replace variation of self-abstraction with variation of context (i.e. simulated realities), potentially widening the measured behavioral domain. Furthermore, the present study shifts the application of a personality test to an LLM from a strongly anthropomorphizing scenario in the case of Likert-type questionnaires to a less anthropomorphic format in the case of an SJT. However, given that the personality-SJT was developed for the measurement of humans and therefore centers real-life scenarios around human experiences, an LLM is still required to predict behavior in the physical world. Consequently, anthropomorphization is not fully removed but instead constrained to a behavioral scenario when applying the personality-SJT to ChatGPT, making the problem methodologically more accessible. \\

This behavioral focus of the personality SJT may also be of practical relevance for developers interested in shaping the behavioral aspects of an LLM, as an established framework such as the Big-Five personality traits offers a well-studied description of typical as opposed to maximum performance. From this perspective, the present methodology should not be interpreted as a solution but as a step toward examining whether the LLM behavior might be organized in a similar way. \\

\subsubsection{Data structure resulting from SJTs}

Given the coarse nature of the data resulting from binarization of SJT-questions with 4 possible answers (2 for each binary category), it is important to acknowledge that, rather than being a design flaw, this is a property of the measurement design in combination with repeated sampling of algorithmic variation. As such, it becomes evident that differences between aggregate-scores lack an external anchor of what can be interpreted as a meaningful difference rather than sampling variation resulting from a temperature setting. While in humans, distributional similarity, psychometric validity and a larger nomological structure can often be established for novel measurement tools, this structure is currently lacking in the realm of large language models. While comparing within language gaps to between language gaps, as has been done in the present study, yields a reference point for interpretation, embedding psychometric differences from SJTs between LLMs in a larger nomological network would involve a multitude of investigations. These could include repeated measurement and comparison across different temperatures, initial system prompts, models families and versions as well as languages and additionally, the establishment of predictive thresholds of outputs in real tasks. \\

\subsubsection{Comparison of SJT-derived scores to human norm scores}

When comparing LLM-generated answers to a personality SJT to human-derived values, it is important to stress that this comparison is not substantive but rather descriptive in nature. While comparing LLM-values with human values can orient the researcher and provide a descriptive space for LLM behavior in human terms, it cannot justify the humanization of an LLM. Accordingly, the changed rank order and direct deviation of most LLM-facet values facets from human facet values does not reflect human mimicry, but could be carefully interpreted as reflecting alignment training of the LLM as a "helpful assistant". Both higher Conscientiousness and higher Openness that were observed in the LLM-sample fall in line with the expectations of a helpful assistant, while on face value, lower Agreeableness in the LLM-sample does not. However, being a "helpful assistant" is conceptually different from human Agreeableness, which involves altruism, trust and compliance. More generally, studying the differences of typical behavior in the human in comparison to the LLM-domain might help clarify which aspects of behavior are specific to the human substrate and which reflect general behavioral tendencies of artificial systems.

\subsubsection{Temporal stability and reliability}

Both moderate to good Single-Call reliability as well as moderate to good Krippendorff’s-$\alpha$ indicate that ChatGPT exhibited stable responses under repeated prompting with personality SJTs.  Given that SJTs provide more situational constraints than abstract self-reports, this response stability was in line with expectations. Additionally, these results are consistent with the findings of \citep{Huang2023}, who found satisfactory levels of reliability of GPT-3.5 Turbo when prompted with The Big Five Inventory. This study might be seen as an extension of that finding to a contextualized, situational personality measurement in the form of an SJT. 

Taken together, the present findings suggest that repeated prompting with a personality SJT does not elicit arbitrary variation, but rather structured, partly stable responses.

Lastly, near perfect reliability of the mean of 100 calls suggests that with repeated sampling, personality SJT-responses from LLMs strongly stabilize, raising a practical question of how many calls are needed for stable results in future research.

\subsubsection{Cross lingual differences}

A cross-language comparison of GPT-3.5 Turbo responses to an English and German version of an SJT for personality facets yields a mixed result pattern. On one hand, most of the facets exhibit no clear language effects. However, without a nomological structure, it is not clear which degree of language effect should be deemed meaningful. Additionally, facet ordering (O > C > A > E > N) is preserved across language, and furthermore, with the mean absolute gap-benchmark offering a potential means of interpretation for lack of an external scale, between language gaps across identical traits appear smaller than within language gaps of different traits. Taken together, these results neither support  full cross-language stability nor full instability, but rather point toward behavioral regularity under language context.

For a suitable description of this occurrence, it might be useful to think of personality in LLMs in analogy to recent work in alignment as reflecting a differentiation between a more stable, underlying behavioral organization and a more surface level, context-dependent expression. However, this interpretation should not be viewed as a mechanistic claim about model architecture, but rather a descriptive framework of emergent behavior.

This pattern neither supports a naive humanization nor a total dismissal of the usefulness of a Big-Five-like descriptive space for the classification of behavior in LLMs. Human-derived trait labels could potentially prove useful, even if the underlying structures are not similar.

With variability coming from item heterogeneity, ChatGPT appears to be sensitive to the specific situational content of an SJT question. With large item-heterogeneity overall, some SJT questions appear to react more sensitively to language shifts than others. An investigation into which specific items elicit the largest deviations could provide valuable insight into language biases of the model or training corpus. 

\subsubsection{Limitations and Future Directions}

In the present paper, GPT-3.5 Turbo was studied, not LLMs in general and consequently, findings are restricted to this particular model. Secondly, differing system prompts affect facet scores by varying degrees and additionally, ChatGPT responses are affected by parameter choice (top-p) as well as conversation history. For future investigations, a systematic study of the responses from variation of these parameters could be of interest. 

Additionally, as of writing in 2026, GPT-3.5 turbo represents a legacy model, no longer available for use via API. While the use of this legacy-models facilitates the comparison with much of the older, foundational psychometric LLM literature, it limits the generalizability to LLMs currently in use.

Importantly, the personality SJT used in this study was developed for the measurement of personality facets in humans, incorporating situations that are tied to real-world experiences. While this format offers a description of behavior with a lesser degree of anthropomorphization, it is still not substrate free. Similarly, this paper does not establish that latent personality traits exist in ChatGPT or LLMs. Future studies could focus on establishing criterion validity for LLM-derived personality facets from SJTs.

Furthermore, only two languages with very large training corpora that are linguistically not maximally distinct were studied in this paper. Future studies could focus on the careful translation and validation of personality SJTs and consequently, the responses of LLMs to these instruments.

With scores coming from an aggregate of 22 binary variables, the coarse / semi-discrete data-structure makes interpretation and testing difficult. While item-level Bayesian analysis serves as appropriate for the data-structure, additional research could focus on introducing granularity to SJTs or widening the scenario-space to allow for simpler analysis of aggregate scores. 

Lastly, this paper does not make mechanistic claims about the architecture of GPT-3.5 Turbo or about the existence and implementation of human-like personality traits, but rather focuses on input-output mechanisms. Further research could combine behavioral psychometrics with topics related to mechanistic interpretability.

\section{Conclusion}

Researchers have identified the issue of demanding introspection from a generative large language model as a major obstacle in using the extensive, humanly validated psychometric literature in order to structurally interpret their typical output behavior. Consequently, a meaningful interpretation of LLM behavior along psychometric concepts such as the Big Five personality traits could benefit from assessment that includes contextual information, requiring behavioral intention rather than self-report. In the present paper, we study the response behavior of GPT-3.5 Turbo to a Situational Judgement Test (SJT) developed for the measurement of Big-Five personality facets in humans in two language conditions (German vs. English) by calling 100 responses to the SJT-questionnaire. While response profiles do not seem to mimic profiles obtained from a human sample in the German language condition, item responses exhibit good temporal reliability over 100 calls under default sampling settings. A Bayesian item-level model reveals that across German and English language, changing language condition likely introduces a response shift in one out of five of the Big-Five facets, namely in Neuroticism, while magnitude and direction remain less clear for others. Additionally, across language conditions, descriptive ordering of facet scores (O > C > A > E > N) is preserved. Furthermore, considering the lack of an external anchor for meaningful score differences, between language gaps of the same trait are generally smaller than average within language gaps across facets, hinting at partial behavioral regularity across English and German SJT-responses. These results support neither total randomness nor total regularity when applying context-rich human-derived personality measures to LLMs, leaving them as potentially useful behavioral descriptors without assuming the existence of human-like personality traits.

\end{document}